# LangState: Evaluating What Multilingual Agent Memory Keeps After a Correction

Shivam Negi[1]*, Arpit Rawat[1,2], Rashi Jain[3], Spandan Ghose Chowdhury[4]

[1] Northeastern University, Boston, MA, USA
[2] Sinch Mailgun, Dallas, TX, USA
[3] University of Texas at Dallas, Richardson, TX, USA
[4] Georgia Institute of Technology, Atlanta, GA, USA

*Corresponding author:* negi.sh@northeastern.edu
*Coauthors:* rawat.a@northeastern.edu, rxj210013@utdallas.edu, spandan_gc@gatech.edu

## Abstract

An AI assistant can report a corrected fact while omitting another fact that still applies. It can also give the right answer after a correction takes effect even if it applied the change too early. LangState provides two sets of multilingual test cases to detect these failures. In 48 held-out episodes with English, Hindi, and Spanish source texts, automated judges rated both A-MEM and Mem0 1.0.11 correct on every updated fact. A-MEM included the unchanged fact in all 48 answers and Mem0 included it in 37. The memory records showed that ten of the missing facts were never stored and one was overwritten before retrieval. In a separate test of 48 variants of four English–Hindi timelines, Mem0 1.0.11 passed 41 branches and Mem0 2.2.1 passed 47. In a post hoc analysis, we rescored the older release using only the final temporal probe and the unchanged fact. All 48 branches passed. The release includes the test cases, scored answers, and a script to reproduce both sets of scores.

## 1 Introduction

An AI assistant with memory stores information from earlier messages and retrieves it when answering later questions. After a correction, an answer can state the new value correctly while omitting a fact that still applies. An answer can also be correct after a change even if the assistant started giving the new value too early.

LangState provides two sets of controlled multilingual cases to test these failures. The first checks whether the assistant states the corrected fact and still includes an unrelated fact. The second compares answers immediately before, at, and after a correction takes effect. When an answer omits a fact, we inspect the memory saved after each write and the records returned by retrieval to see where the information was lost.

In an illustrative handoff, one colleague tells a shared assistant in English that a pickup is at Gate 2 between 2 and 4 p.m. Another tells it in Hindi to switch to Gate 3 starting at 3 p.m. The assistant should give Gate 2 before 3 p.m. and Gate 3 from 3 p.m. onward. The pickup window stays 2 to 4 p.m. in either answer.

# 2 Related work

LongMemEval includes temporal reasoning and knowledge updates in a broader benchmark of chat memory (Wu et al., 2025). XQA-DST studies cross-lingual dialogue state tracking (Zhou et al., 2023). According to Rawat et al. (2026), IndicRipple analyzes the impact of factual edits done in multiple languages, alongside the preservation of relations that are irrelevant to the relation being edited (unrelated relations). To distinguish the memory storing, retrieving and applying processes, EvalMem is used (Liu et al., 2026). LangState asks whether a correct answer about the changed field can conceal a loss in another field or an error at an earlier time. The method uses records saved before and after each write to investigate individual failures.

A-MEM organizes memory as linked notes (Xu et al., 2025). Mem0 extracts facts and applies operations to its external memory store (Chhikara et al., 2025). We compare the systems through their recorded configurations. We also make a comparison between two Mem0 versions with the same temporal material. The comparison is for the configuration as a whole including changes to extraction and retention.

# 3 Materials and methods

## 3.1 Held-out answer preservation

The held-out set contains 48 episodes. Each episode has three writes: an unrelated fact, the old value of a target field, and a correction to that value. Target fields cover location, ownership, count and time. Each episode uses one old-value-to-correction language sequence: English to English, Hindi to Hindi, Spanish to Spanish, English to Hindi, Hindi to Spanish, or Spanish to English. Each sequence has eight episodes, with two episodes for each target field. The first unrelated fact write is balanced between the three languages. The resulting source templates have been produced using an AI assistant.

Each episode was run once with A-MEM and once with Mem0 version 1.0.11 giving us 48 pairs of complete episodes. The beginning of each run was an empty store, and GPT-5.2 was used for memory generation and answering. The source records were multilingual, the questions and answers were in English, and retrieval used multilingual MPNet embeddings. The reader received up to five retrieved records. We designed our cases and analysis plan prior to data collection.

### 3.1.1 Answer rubric

The updated-fact check passes if the answer states the corrected value as current without treating the old value as current. The unchanged-fact check passes if the answer includes the unchanged fact with its meaning intact. A contradiction or omission fails this check. Paraphrases can pass either check. A fact in storage or retrieved context alone cannot earn a positive label. The rubric allowed yes, no, unclear, and source ambiguous. The primary analysis compared yes with all other scored labels.

### 3.1.2 Original scoring and paired analysis

The source, the question, the retrieved context and the answer were viewed by judges with the memory system identity hidden. Two Claude judges each scored all 96 answers in opposite orders. The Gemini judge initially scored 93. The available judges agreed on both endpoints for every answer, so the planned two-vote rule covered all 48 pairs. The three missing Gemini scores were obtained after extra retries beyond the planned limit and did not affect the majority labels. We computed a two-sided exact McNemar test for unchanged-fact answers, and a two-sided Fisher exact test for empty first-write extraction in English versus Hindi. We report Spanish extraction counts descriptively.

#### 3.1.3 Storage trace

For each unchanged-fact answer failure, we inspected the extraction result, the state saved after each write, and the retrieved records. If the first write stored the fact, later snapshots show whether another write removed or replaced it. If the fact remained in storage, the retrieved records help distinguish a retrieval miss from an omission in the answer. We used record identifiers and text to track what changed at each write.

### 3.2 Frozen temporal comparison

The temporal set uses four timeline designs: a scheduled replacement, an expiration, adjacent finite intervals, and a bounded exception to a continuing default. Each timeline crosses two initial-store languages and two correction languages, English and Hindi, with three correction wordings. The correction refers to the old value indirectly, names it, or states the intervals explicitly. This gives 48 branches. Each wording starts from an independent copy of the appropriate initial store. An AI assistant helped prepare the materials, and a model checked source equivalence before collection.

We ask questions one second before, exactly at, and one second after each boundary. A branch passes only if every boundary answer and the answer about an unrelated property match the fixed reference answers. Fig. 1 illustrates this rule for the pickup illustration. The evaluated branches are separate from this example.

***Fig. 1** Illustrative pickup handoff showing the gate before, at and after the correction. The arrival window remains fixed. OpenAI Codex generated the typeset schematic from this example*

| Before | At the change | After |
| --- | --- | --- |
| 2:59:59 p.m. | 3:00:00 p.m. | 3:00:01 p.m. |
| Gate 2 | Gate 3 | Gate 3 |

**Unchanged at all three probes:** arrival window, 2–4 p.m.

Mem0 1.0.11 and 2.2.1 received the same materials, probes, reader prompt and scorer. There was one English-language GPT-5.2 response per branch and version. In both setups, GPT-5.2 was utilized for extraction and reading, and the multilingual MPNet embeddings were used, alongside vector-only retrieval up to ten records. Hybrid retrieval is not used in the comparison. The scorer compared each answer field with its fixed reference, using a lookup for known aliases. Exact matching and alias-aware scoring gave the same branch totals.

In the full-history control, the reader received the original input history for each branch. The version comparison reused these responses because the control inputs were identical. In a post hoc analysis, we rescored the older release using only the last temporal probe and the unrelated property.

### 3.3 Coauthor review

Shivam Negi, Rashi Jain and Arpit Rawat divided the bilingual review evenly across the held-out set and a separate 21-case diagnostic packet. The coauthors revised some review labels. Table 1 reports the original model-judge labels. The coauthor review is not included in either main table.

# 4 Results

## 4.1 Updated and unchanged facts in the answer

Table 1 reports the original automated answer scores for the 48 matched episodes. Both systems gave the correct updated fact in every episode. A-MEM included the unchanged fact in 48 answers and Mem0 included it in 37. The paired difference was 22.9 percentage points. All 11 discordant pairs favored A-MEM (two-sided exact McNemar $p = 0.000977$).

***Table 1.*** *Held-out answer scores from automated model judges (48 paired episodes).*

| Answer endpoint | Mem0 1.0.11 | A-MEM |
| --- | ---: | ---: |
| Corrected fact stated as current | 48/48 | 48/48 |
| Unchanged fact correctly included | 37/48 | 48/48 |

Counted scores are the original scores from automated model judges. The coauthor review was separate.

## 4.2 Where the unchanged fact was lost

Ten of Mem0's 11 omissions followed an empty extraction during the first write. In the remaining episode, the first write stored the object's casing material. The next write assigned an owner, reused the same memory identifier, and replaced the casing record. A third write corrected the owner. The assistant answered correctly about ownership, but the casing fact was already gone when retrieval ran. The answer and retrieved records alone could not show whether the fact had survived in storage.

An empty first extraction can be checked against the extractor output and the first saved snapshot. An overwrite can be checked by matching record identifiers across the snapshots before and after a write. Among the 11 failures, the audit found no case in which a surviving fact was missed at retrieval.

The first extraction was empty in 5 of 16 English-first Mem0 episodes, 1 of 16 Hindi-first episodes and 4 of 16 Spanish-first episodes. The planned English–Hindi comparison did not establish a difference (two-sided Fisher exact $p = 0.172$). No Mem0 answer was scored as stale, leaving no cases for the planned check linking stale answers to empty correction extractions.

## 4.3 Final answers and temporal boundaries

Mem0 1.0.11 passed 41 of 48 temporal branches. Version 2.2.1 passed 47. Seven branches went from fail to pass and one branch went from pass to fail. Table 2 shows the scores by timeline. The shared full-history control passed 48/48 branches. In the post hoc reanalysis, the same result was achieved by scoring only the last temporal probe and the unrelated property (48/48 for the older release). The shorter rule missed all seven failures seen with the full rubric.

***Table 2.** Temporal branch scores on all 48 branches, for the full rubric (one reader draw per branch per version). The shared full-history control is described in the text.*

| Timeline | Mem0 1.0.11 | Mem0 2.2.1 |
| --- | ---: | ---: |
| Scheduled replacement | 7/12 | 12/12 |
| Expiration | 10/12 | 11/12 |
| Adjacent finite intervals | 12/12 | 12/12 |
| Bounded exception | 12/12 | 12/12 |
| All native branches | 41/48 | 47/48 |

Both versions retrieved all active records in these small stores. In the one branch that failed on Mem0 2.2.1, a retrieved record gave the exact expiration time. The reader still answered that the value was unknown at and after the cutoff, when the reference answer was inactive. The versions differ in both extraction and record retention, so the comparison cannot isolate the effect of either change.

## 5 Resource structure and reuse

To replay a held-out case, use the source messages in order, their languages, the target field, its corrected value, the unchanged fact, and the reader question. To audit a run, save the per write extraction, the saved state after each write, the retrieved entries and the answer. Answer ballots should be kept separately and keyed to the run. These two ballot sets can now be compared, using the original and revised ballot sets and without rewriting the trace.

In addition, a temporal branch shall have a timeline identifier, the correction wording, the intervals it is to be judged over, a time zone or explicitly specified reference time, and the question to be answered at each probe. Using the timeline identifier helps to ensure that results can be reported within the timeline and prevents different wordings being considered separate samples. At boundaries, log the state that is expected at the boundary: The lack of clarity around 'includes' or 'does not include' may otherwise appear to be a 'storage' or 'reading' error.

There are three comparisons in the resource. An evaluator can then look for omissions between the current-answer and unchanged-fact labels, examine execution traces and look for where they have lost information and re-evaluate and score the same answers in time with and without boundary probes. An adaptation of the protocol in a larger store should include the complete history control and log the information that the reader retrieved. In a small store, retrieval may return every active entry. A larger store can introduce retrieval omissions of its own.

## 6 Scope and limitations

The differences measured are valid for the test systems, versions and materials. The preservation study is within the reader language context of English. Only some of the potential switches are included in the language sequences. The temporal study spans 4 base timelines, incorporates wording and language changes, with one reader response per branch and version. This design cannot establish a general language effect or show how stable a branch result would be across repeated runs.

The original held out answer judgments were mechanised. Two of the judges used separate contexts from the same model family. Judges' consensus does not imply consensus with human assessors. The counts are those reported after the original automated scoring and no estimate is made of the impact of the coauthor revisions. Trace diagnosis is targeted on the failures observed. An identifier and text-based rewrite detection is more specific than a rewrite detection of semantic equivalence.

The pickup example shows why the checks can matter when two people rely on the same record. The study does not quantify the handoff behavior, the verification burden or effectiveness of the interface. It is good practice to verify that the new fact, unchanged fact and effective boundary are correct – this can highlight any mistake even though the final answer is correct.

# Statements and Declarations

## Data and code availability

The study cases, along with the answers as captured, the original scoring labels, derived trace findings and an offline verifier are available in the LangState evaluation data release (v1.0.0). Experiment code can be provided on request to the corresponding author.

## Author contributions, funding and competing interests

All four authors helped prepare the manuscript. Negi, Rawat, and Jain shared the bilingual review equally. Chowdhury helped conduct the experiments. This work received no funding. The authors declare no competing interests.

## AI use

OpenAI Codex assisted with experiment execution. Claude and Gemini scored the held-out reader answers.

# References

Chhikara, P., Khant, D., Aryan, S., Singh, T., & Yadav, D. (2025). Mem0: Building production-ready AI agents with scalable long-term memory. In *Proceedings of the European Conference on Artificial Intelligence* (pp. 2993–3000). https://doi.org/10.3233/FAIA251160

Liu, Z., Zhong, J., Han, R., Wu, Z., Tang, S., He, C., Yang, Y., Qiu, Y., Wang, A., Liang, X., Xie, G., Xue, X., Li, G., Zhang, H., & Wang, W. (2026). EvalMem: An operation-level diagnostic framework for long-term memory systems. In *Findings of the Association for Computational Linguistics: EMNLP 2026* (pp. 24002–24034). https://doi.org/10.18653/2026.findings-emnlp.1134

Rawat, G., Venkatesh, S., Javaji, S. R., & Zhu, Z. (2026). IndicRipple: Measuring cross-lingual ripple effects of knowledge editing in Indic languages. In *Proceedings of AACL-IJCNLP 2026* (pp. 3801–3819). https://doi.org/10.18653/2026.aacl-long.171

Wu, D., Wang, H., Yu, W., Zhang, Y., Chang, K.-W., & Yu, D. (2025). LongMemEval: Benchmarking chat assistants on long-term interactive memory. In *International Conference on Learning Representations*. https://doi.org/10.48550/arXiv.2410.10813

Xu, W., Liang, Z., Mei, K., Gao, H., Tan, J., & Zhang, Y. (2025). A-MEM: Agentic memory for LLM agents. In *Advances in Neural Information Processing Systems* (Vol. 38). https://doi.org/10.52202/085713-0593

Zhou, H., Iacobacci, I., & Minervini, P. (2023). XQA-DST: Multi-domain and multi-lingual dialogue state tracking. In *Findings of the Association for Computational Linguistics: EACL 2023* (pp. 999–1009). https://doi.org/10.18653/v1/2023.findings-eacl.73